\documentclass[journal]{IEEEtran}
\usepackage[T1]{fontenc}
\usepackage[utf8]{inputenc}
\usepackage{amsmath,amssymb}
\usepackage{graphicx,booktabs,algorithmic,url,cite}
\usepackage{textcomp,array}
\newtheorem{theorem}{Theorem}
\newtheorem{proposition}{Proposition}
\newtheorem{corollary}{Corollary}

\input{values}
\input{suppnums}
\begin{document}
\title{Hierarchical Place-Value Columns: One-Shot Sequence Memory with Provable Finite-Precision Recall}
\author{Mu-Chun~Su and Yi-Zeng~Hsieh,~\IEEEmembership{Senior~Member,~IEEE}%
\thanks{This work has been submitted to the IEEE for possible publication. Copyright may be transferred without notice, after which this version may no longer be accessible.}%
\thanks{\emph{(Corresponding author: Yi-Zeng Hsieh.)}}%
\thanks{M.-C. Su is with the Department of Computer Science and Information Engineering, National Central University, Taoyuan 320317, Taiwan.}%
\thanks{Y.-Z. Hsieh is with the Department of Electrical Engineering, National Taiwan University of Science and Technology, Taipei 106335, Taiwan (e-mail: yzhsieh@mail.ntust.edu.tw).}%
\thanks{This article has supplementary material with further results and all experimental settings.}%
\thanks{Code: \protect\url{https://github.com/YiZengHsieh/hpvc-sequence-memory}}%
\thanks{Demo: \protect\url{https://yizenghsieh.github.io/neural-column-memory/en.html}}%
\thanks{Video: \protect\url{https://www.youtube.com/watch?v=nE3DRqe8YL4}}}
\markboth{IEEE Transactions on Emerging Topics in Computational Intelligence}{Su and Hsieh: Hierarchical Place-Value Columns}
\maketitle

\begin{abstract}
A memory that stores every sequence after one exposure, forgets none, finds each from a distorted cue and predicts new ones, all with coarse weights and over a lifetime, is a long-term goal of brain-inspired computing. We study what stands in its way and remove one obstacle. In an early neural-column model, a symbol seen at position $k$ adds $2^{-k}$ to one synaptic weight. We prove when such a weight supports exact recall, that binary digits tolerate the largest possible error, and that under a fixed error every memory can hold only a bounded number of digits per weight. Hierarchical place-value columns respect this bound: each weight holds a few digits, and units store units, so the tolerated error does not depend on sequence length. The same weights are the match masks of bit-parallel string matching and serve recall, elastic retrieval and prediction. Seventeen experiments test the theory and measure the remaining distance. The memory recalls 262\,144 symbols exactly, retrieves 96.6\,\% of chorale melodies at an error rate of 0.4 against 28.9\,\% for the original read-out, and keeps all melodies after sequential storage. Projections over ten years show that better devices and faster processors alone do not reach the goal: ten doublings of weight resolution let a flat column recall none of 372 melodies, search time grows with everything stored, and prediction gains only \V{e17gain} points per tenfold increase in data.
\end{abstract}


\section{Introduction}
\IEEEPARstart{A}{n} agent that remembers a melody or a gesture after one exposure must store the order of events, recover it from a distorted cue, and keep it when new sequences arrive. The memory-prediction framework of Hawkins and Blakeslee~\cite{hawkins2004} places this ability at the center of intelligence: the neocortex stores sequences of sequences, recalls them auto-associatively and uses them to predict its input, with the cortical column~\cite{mountcastle1997} as the repeating unit.

Current models meet these demands only in part. Recurrent networks~\cite{hochreiter1997}, Transformers~\cite{vaswani2017} and state-space models~\cite{gu2023} predict well, but they need many gradient steps and overwrite old sequences when trained on new ones~\cite{mccloskey1989,kirkpatrick2017}. Hopfield-type networks store patterns in one step~\cite{hopfield1982,krotov2016,ramsauer2021}, yet they compare position by position and are fragile when a symbol is inserted or lost. Hierarchical temporal memory (HTM) follows the cortical account closely~\cite{hawkins2016,cui2016}, but its segments become reliable only after several presentations.

A recent theory shows that a pretrained language model can store one long episode with few parameters per event, and it leaves the storage of many episodes without forgetting to future work~\cite{stepanyants2026}.

\emph{The long-term problem.} The full goal is a memory that accompanies an agent for a lifetime. It stores every sequence after one exposure, loses none, finds each from a distorted cue, predicts sequences it has never met, and uses weights of fixed and coarse precision. Each demand has been met alone or on a small scale. We know of no system that meets all of them together at the scale of a lifetime, and in our assessment none will within the next ten years. Three obstacles make a breakthrough hard, and progress in hardware alone is unlikely to remove them.
\begin{enumerate}
\item \emph{Precision is exponentially expensive.} One more symbol in the same weight requires twice as many distinguishable levels. Advanced memristors offer 2048 levels~\cite{rao2023}, or 11 binary digits. If this number doubled every year, ten years would add ten digits. We prove that no code escapes this law (Theorem~\ref{th:need}).
\item \emph{Tolerant search is expensive.} A cue with lost or inserted symbols must be aligned with what is stored. The longest common subsequence (LCS) of two sequences cannot be computed in strongly subquadratic time unless a central conjecture of complexity theory fails~\cite{abboud2015}. An exhaustive search grows with the cue and with the whole past of the agent. Indexes reduce this cost, but their guarantees weaken as errors become frequent.
\item \emph{Storing is not understanding.} A memory that keeps everything predicts by precedent, and precedents become useful only slowly as data grow. A network that abstracts overwrites what it has stored. How one set of coarse weights could do both, in a single pass through a lifelong stream, is unknown.
\end{enumerate}

\emph{Our step.} We remove the first obstacle and measure the other two. The starting point is a neural-column model that the first author introduced in a lecture in 2016. A neuron receives one connection from each basic unit, and when unit $i$ wins at step $k$ the connection grows by $2^{-k}$. After the word \emph{applaud}, the weight from \emph{a} equals $2^{-1}+2^{-5}$. Repeated doubling and subtraction reads the word back. One pass is enough, and each weight is a binary number whose digits mark the positions of one symbol. Three questions have remained open: how many symbols a physical weight can hold, how much noise it tolerates, and whether the place values are a sensible basis for similarity.

We answer the three questions and derive \emph{hierarchical place-value columns} (HPVC) from the answers. HPVC is not a software technique for faster matching. Its form follows from weight precision: a bounded weight under a fixed error holds few digits (Theorem~\ref{th:need}), so a long sequence must be divided among many weights, and the precision of the device sets the length of each part. The weights that result are, without further computation, the match masks of a tolerant comparison (Proposition~\ref{pr:mask}). The building blocks themselves, namely chunks, shared nodes and bit-parallel computation of the LCS~\cite{crochemore2001,hyyro2005}, are known, and we do not claim them as new. Our contributions are the following.
\begin{enumerate}
\item \emph{Limits of a weight.} We give a necessary and sufficient condition for exact recall from $p$-bit weights and the recall probability of random sequences (Theorem~\ref{th:span}, Corollary~\ref{co:prob}). We show that base~2 has the largest error tolerance of all codes for a bounded weight (Theorem~\ref{th:margin}), and that under a fixed error the number of digits per weight is bounded for \emph{every} memory of this kind (Theorem~\ref{th:need}).
\item \emph{A memory that respects the limits.} HPVC keeps at most $m$ digits in each weight and recalls sequences of any length under a fixed error bound (Theorem~\ref{th:hier}). Four-bit weights suffice for $m=4$ if the addresses that link the units are stored reliably.
\item \emph{One representation.} We show that one-shot learning in a column produces exactly the match masks that bit-parallel alignment requires (Proposition~\ref{pr:mask}). Recall, elastic retrieval, fragment search and prediction therefore read the same weights, and no index is built.
\item \emph{A critical evaluation.} Fourteen experiments compare HPVC with classical, associative, brain-inspired and trained alternatives and report where it loses as well as where it wins. Three more measure the distance to the long-term goal and project it over ten years.
\end{enumerate}

\section{Related Work}\label{sec:related}
\emph{Cortical models.} HTM represents temporal context by the choice of cells within minicolumns~\cite{hawkins2016} and handles branching sequences online~\cite{cui2016}. It has a spiking implementation~\cite{bouhadjar2022} and hardware support~\cite{bera2026}. Predictive attractor models learn sequences in one pass and sample several continuations~\cite{mounir2024}. Brain-inspired predictors also appear in applications such as electroencephalography~\cite{wang2026}. A place-value column instead keeps all positions of a symbol in one weight, which allows an exact analysis.

\emph{Associative memories.} Hopfield networks recall static patterns~\cite{hopfield1982}, and the pseudo-inverse rule separates correlated ones~\cite{personnaz1986}. Asymmetric couplings store sequences~\cite{sompolinsky1986}, and dense variants raise the capacity of both kinds~\cite{krotov2016,ramsauer2021,chaudhry2023,farooq2025}. Recent work analyzes very long limit cycles~\cite{kumar2026} and guided transitions between memories~\cite{betteti2026}. These results count patterns per neuron. We ask how many ordered symbols fit into one weight of given precision.

\emph{Sequences in numbers and vectors.} Siegelmann and Sontag~\cite{siegelmann1995} encoded stacks as rational numbers, and Ti\v{n}o~\cite{tino1999} and Ti\v{n}o and Dorffner~\cite{tino2001} mapped symbol sequences to points of an iterated function system. Those codes keep one state for the whole sequence and favor the latest symbol. The column keeps one number per symbol and favors the first. Hyperdimensional codes superpose position-bound vectors~\cite{plate1995,kanerva2009}, and their capacity is well studied~\cite{frady2018,kleyko2023,schlegel2022,clarkson2026}. Gated updates limit their growth in streams~\cite{snyder2026}. Finite precision also constrains recurrent models: with a bounded number of state bits they remain finite-state machines~\cite{zubic2026}, and rounding erases small updates of low-bit states~\cite{li2026}.

\emph{Alignment and continual learning.} Edit distance~\cite{levenshtein1966} and dynamic time warping (DTW)~\cite{sakoe1978} compare sequences of different length. Bit-parallel algorithms pack the dynamic program into machine words~\cite{baezayates1992,myers1999,allison1986,crochemore2001,hyyro2005}, starting from a table of symbol occurrences. That table is what the column learns. Grammar compression also reuses repeated phrases~\cite{nevill1997}, whereas our chunks serve bounded precision. Catastrophic interference is commonly reduced by regularization, as in elastic weight consolidation (EWC)~\cite{kirkpatrick2017}, by replay, or by a fast memory that is not consolidated into a slow one~\cite{rawlinson2026}. HPVC is of the last kind.

\section{Limits of a Place-Value Weight}\label{sec:flat}
This section states the encoding, recall and scoring rules of the original model in full. Our implementation reproduces its worked example \emph{applaud}, including the weights and the two scores given in Section~\ref{sec:sim}.

\subsection{Encoding and Recall}
\begin{figure*}[!t]
\centering\includegraphics[width=.97\textwidth]{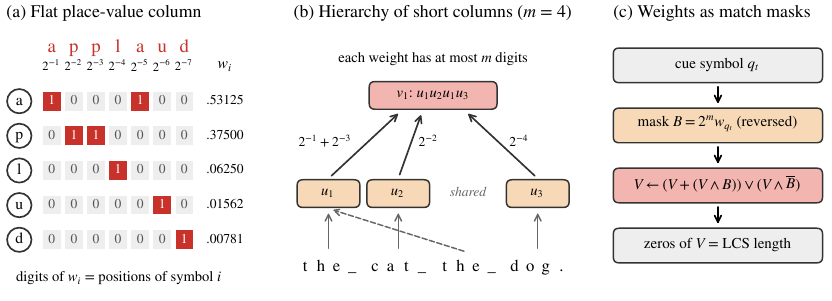}
\caption{Overview. (a) A flat column stores one weight per symbol, and the binary digits of the weight are the positions of that symbol. (b) HPVC limits each weight to $m$ digits. Level-1 units hold $m$ symbols, level-2 units hold $m$ level-1 units, and a repeated chunk (dashed arrow) is stored once. (c) Read in reverse order, a weight is the match mask of a symbol, so elastic similarity needs only word operations on stored weights.}
\label{fig:schematic}
\end{figure*}

Let $s=(s_1,\dots,s_L)$ be a sequence over $\{1,\dots,M\}$. A flat column with base $\beta>1$ stores
\begin{equation}
w_i=\sum_{k=1}^{L}\beta^{-k}\,[s_k=i],\qquad i=1,\dots,M, \label{eq:enc}
\end{equation}
where $[\cdot]$ is 1 for a true argument and 0 otherwise. The original model uses $\beta=2$. At step $k$ only the weight of the active symbol changes (Fig.~\ref{fig:schematic}(a)). Recall sets $r_i^{(0)}=w_i$ and repeats, for $k=1,\dots,L$,
\begin{equation}
\hat s_k=\arg\max_i r_i^{(k-1)},\quad r_i^{(k)}=\beta r_i^{(k-1)}-[i=\hat s_k]. \label{eq:wta}
\end{equation}
For $\beta=2$ we also use a \emph{strict} variant. It doubles all residuals, subtracts 1 from each that reaches 1, and reports a failure unless exactly one did.

\subsection{Finite Precision}
Let weights have a $p$-bit significand with rounding to nearest, ties to even, and no underflow~\cite{goldberg1991}. Let $f_i$ and $l_i$ be the first and last positions of symbol $i$.
\begin{theorem}[Span condition]\label{th:span}
Let $\beta=2$ and let $s$ contain at least two distinct symbols. The strict read-out returns $s$ if and only if $l_i-f_i+1\le p$ for every symbol $i$ in $s$.
\end{theorem}
\begin{IEEEproof}
\emph{Sufficiency.} Every partial sum of $w_i$ is a multiple of $2^{-l_i}$ and is smaller than $2^{-f_i+1}$. Its significand needs at most $l_i-f_i+1\le p$ bits, and no rounding occurs. Doubling, and subtracting 1 from a number in $[1,2)$, are exact, so the read-out extracts the true digits.

\emph{Necessity.} Let $l_i-f_i+1>p$. The exact $w_i$ has nonzero digits at $f_i$ and $l_i$ and cannot be represented, so the stored value $\hat w_i$ differs from it. As rounding is monotone, $\hat w_i\ge2^{-f_i}$. Hence $\hat w_i$ is a multiple of $2^{-(f_i+p-1)}$ with $f_i+p-1<l_i\le L$. If $\hat w_i<1$, the expansions of $w_i$ and $\hat w_i$ both end by position $L$ and differ at some position up to $L$. If $\hat w_i=1$, symbol $i$ is active at every step, which is wrong wherever another symbol occurs. At the first position with any wrong digit, the active set differs from $\{s_k\}$, and the output is a failure or a wrong symbol.
\end{IEEEproof}
A constant sequence is the only exception. Its weight rounds up to 1, which reads out as the same symbol forever.
\begin{corollary}[Random sequences]\label{co:prob}
For independent uniform symbols and $L=p+r$, $1\le r\le p$,
\begin{equation}
P(\text{exact})=\mathbb{E}\Big[\prod_{j=1}^{r}\Big(1-\frac{D_j}{M}\Big)\Big]+M^{1-L}, \label{eq:prob}
\end{equation}
where $D_j$ is the number of distinct symbols among the first $j$.
\end{corollary}
\begin{IEEEproof}
The span condition fails if and only if $s_a=s_b$ for some $b-a\ge p$. With $b=p+j$ this requires $a\le j$, so $s_{p+j}$ must avoid the $D_j$ symbols among $s_1,\dots,s_j$. As $r\le p$, the positions $1,\dots,r$ and $p+1,\dots,p+r$ are disjoint. Conditioned on the first $r$ symbols, the events are independent with probability $1-D_j/M$. The term $M^{1-L}$ is the probability of a constant sequence.
\end{IEEEproof}
The law depends on the excess $L-p$ and not on $L$, apart from the negligible last term.

\subsection{Noisy Weights}
Let the read-out receive $w_i+n_i$ with $|n_i|\le\varepsilon$, as in analog or quantized synapses.
\begin{theorem}[Margin]\label{th:margin}
(a) For $\beta\ge2$ and $m$ symbols, recall by \eqref{eq:wta} is exact whenever $\varepsilon<\beta^{-m}/2$. (b) Consider any code that stores every binary string of length $m$ in one weight $w\in[0,A]$, with any decoder. Correct decoding under all errors $|n|\le\varepsilon$ requires $\varepsilon<A/(2(2^m-1))$. The base-2 code, for which $A=1-2^{-m}$, meets this limit.
\end{theorem}
\begin{IEEEproof}
(a) Assume that the first $k-1$ outputs are correct. The residual of the true symbol is at least $\beta^{-1}$, and every other noise-free residual is at most $\sum_{j=2}^{m-k+1}\beta^{-j}$. The noise has grown to $\beta^{k-1}n_i$. Step $k$ is correct if $2\varepsilon<\Delta_k$ with
\begin{equation}
\Delta_k=\frac{(\beta-2)\beta^{-k}+\beta^{-m}}{\beta-1}\ge\frac{(\beta-2)+1}{\beta-1}\,\beta^{-m}=\beta^{-m},
\end{equation}
since $\beta\ge2$ and $k\le m$. Induction completes the proof. (b) The intervals of radius $\varepsilon$ around the $2^m$ code values must be disjoint, and two of these values are at most $A/(2^m-1)$ apart. The base-2 values are the multiples of $2^{-m}$ up to $1-2^{-m}$, so their spacing equals this bound.
\end{IEEEproof}
No other use of the same range is safer than base 2, but the tolerance halves with every symbol. Larger errors can cost base 2 even its first symbol, whereas $\beta>2$ protects a prefix.
\begin{theorem}[Prefix horizon]\label{th:horizon}
Let $\beta>2$ and $g(\beta)=(\beta-2)/(2\beta(\beta-1))$. For any $L$ and $\varepsilon<g(\beta)$, at least the first $K=\lceil\log_\beta(g(\beta)/\varepsilon)\rceil$ symbols are recalled correctly.
\end{theorem}
\begin{IEEEproof}
Let $L\to\infty$ in the proof of Theorem~\ref{th:margin}(a). The gap at step $k$ becomes $\beta^{-1}-\beta^{-1}/(\beta-1)=2g(\beta)$, and a difference of two amplified errors is at most $2\varepsilon\beta^{k-1}$. Step $k$ is correct if $\varepsilon\beta^{k-1}<g(\beta)$, that is, if $k-1<\log_\beta(g(\beta)/\varepsilon)$. The number of such $k\ge1$ is $K$.
\end{IEEEproof}
The horizon grows only with the logarithm of the signal-to-noise ratio. The next result shows that this is not a defect of the code.
\begin{theorem}[Bounded digits are unavoidable]\label{th:need}
Let a memory consist of $W$ weights in $[0,A]$, set by any deterministic rule and read by any decoder. If it recalls every sequence in $\{1,\dots,M\}^L$ under all weight errors of magnitude up to $\varepsilon$, then
\begin{equation}
W\ge\frac{L\log_2M}{\log_2\!\big(\lfloor A/(2\varepsilon)\rfloor+1\big)}. \label{eq:need}
\end{equation}
\end{theorem}
\begin{IEEEproof}
Divide $[0,A]$ into $n=\lfloor A/(2\varepsilon)\rfloor+1$ half-open cells of width $2\varepsilon$. If two sequences had all their weights in the same cells, each pair of weights would differ by less than $2\varepsilon$, and one perturbed state would be compatible with both. Hence $M^L\le n^W$.
\end{IEEEproof}
A fixed error thus fixes the number of digits per weight, and the number of weights must grow in proportion to $L$.

\subsection{Similarity}\label{sec:sim}
The original read-out scores a cue by $S=\sum_{k\in\mathcal{M}}2^{-k}/(1-2^{-L})$, where $\mathcal{M}$ is the set of matched stored positions. Stored symbols are skipped until the cue symbol is found.
\begin{proposition}[Primacy]\label{pr:primacy}
Let $\mathcal{A}\neq\mathcal{B}$ be the matched positions of two stored sequences of equal length. The sequence that contains the smallest element $k$ of $\mathcal{A}\triangle\mathcal{B}$ has the higher score, since $2^{-k}>\sum_{j=k+1}^{L}2^{-j}$.
\end{proposition}
A sequence that shares only its first symbol with the cue therefore beats one that shares all the others. For \emph{applaud} the scores are $64/127$ and $63/127$. The digits carry no such bias. It enters only when they are summed with their place values.

\section{Hierarchical Place-Value Columns}\label{sec:hpvc}
\subsection{Structure}
Theorem~\ref{th:need} leaves a scalable memory one choice: more weights with few digits each. The simplest arrangement that keeps the order is a hierarchy in which one rule stores symbols in units and units in larger units. HPVC therefore applies \eqref{eq:enc} with $\beta=2$ to units of at most $m$ symbols (Fig.~\ref{fig:schematic}(b)). Each chunk of the sequence becomes a level-1 unit $u$ with weights
\begin{equation}
w_{u,c}=\sum_{k=1}^{m}2^{-k}\,[x_{u,k}=c], \label{eq:unit}
\end{equation}
where $x_{u,k}$ is the $k$-th child of $u$. Only children that occur receive a synapse. The unit indices form a new sequence, which is stored in the same way until one root remains, after $\lceil\log_mL\rceil$ levels. A chunk that already exists reuses its unit, and units are never modified. Recall expands the root level by level with \eqref{eq:wta}. An incomplete unit ends when no residual reaches $1/4$, which under the error bound of Theorem~\ref{th:hier} separates a remaining child from noise. Algorithm~1 summarizes both operations, and Supplement~\SR{sec:algo} gives their complexity.

\begin{figure}[!t]
\hrule\vspace{3pt}
\noindent\textbf{Algorithm 1}\quad Storage and recall in HPVC
\vspace{3pt}\hrule\vspace{4pt}
\begin{algorithmic}[1]
\STATE \textbf{procedure} \textsc{Store}$(s,m)$
\STATE $x\leftarrow s$, $\ell\leftarrow1$
\REPEAT
\STATE cut $x$ into chunks of at most $m$ symbols
\FOR{each chunk $c$}
\IF{level $\ell$ has no unit for $c$}
\STATE create a unit and set its weights by (\ref{eq:unit})
\ENDIF
\ENDFOR
\STATE $x\leftarrow$ indices of the units, $\ell\leftarrow\ell+1$
\UNTIL{$x$ has one element}
\STATE \textbf{procedure} \textsc{Recall}
\STATE $x\leftarrow$ root
\FOR{each level from top to bottom}
\STATE replace every unit in $x$ by its children, read with (\ref{eq:wta})
\ENDFOR
\STATE \textbf{return} $x$
\end{algorithmic}
\vspace{3pt}\hrule
\end{figure}

\emph{Example.} Take $m=4$ and the 16-symbol text \emph{the\_cat\_the\_dog.} of Fig.~\ref{fig:schematic}(b), where \emph{\_} marks a space. The first chunk \emph{the\_} creates unit $u_1$ with four synapses of weight $2^{-1}$, $2^{-2}$, $2^{-3}$ and $2^{-4}$. The chunk \emph{cat\_} creates $u_2$. The third chunk equals the first, so no new unit is needed, and \emph{dog.} creates $u_3$. The root $v_1$ stores the sequence $u_1u_2u_1u_3$ and has only three synapses, with weights $2^{-1}+2^{-3}=0.625$, $0.25$ and $0.0625$. During recall the root emits $u_1$ since $0.625$ is the largest residual. The update (\ref{eq:wta}) then gives the residuals $0.25$, $0.5$ and $0.125$, and $u_2$ follows. All weights are multiples of $2^{-4}$, and an error below $2^{-5}\approx0.031$ in any of them is harmless. A flat column would need 16 digits and tolerate only $2^{-17}\approx7.6\times10^{-6}$.

\begin{theorem}[Length-independent recall]\label{th:hier}
Let every weight carry an error of magnitude below $2^{-(m+1)}$ and let the connections be intact. Then a sequence of any length is recalled exactly. For independent Gaussian errors with standard deviation $\sigma$ and $W$ weights, recall is exact with probability at least
\begin{equation}
\big(1-2Q(2^{-(m+1)}/\sigma)\big)^{W}, \label{eq:bound}
\end{equation}
where $Q$ is the Gaussian tail function and $W\le mL/(m-1)+m\lceil\log_mL\rceil$.
\end{theorem}
\begin{IEEEproof}
Theorem~\ref{th:margin}(a) with $\beta=2$ applies to each unit, and induction from the root gives the sequence. The probability that all errors stay within the margin is \eqref{eq:bound}. Level $\ell$ has at most $\lceil L/m^\ell\rceil\le L/m^\ell+1$ units with at most $m$ weights each, and summation over the levels bounds $W$.
\end{IEEEproof}
Every weight is a multiple of $2^{-m}$, so $m$ bits of resolution suffice, and 16 conductance levels serve $m=4$ whatever the length. The admissible Gaussian noise falls only with $\sqrt{\ln L}$, while a flat column requires it to fall as $2^{-L}$. The number of weights grows linearly in $L$, as Theorem~\ref{th:need} demands of any memory that relies on its weights alone. HPVC is one way to respect that law, not the only one. It assumes that the connection from a unit to its child is a discrete address that noise does not alter, and so moves part of the burden from precision to connectivity. This has a cost in hardware: the addresses need digital memory or protected routing beside the analog weights. For $m=4$ they make up 67--72\,\% of the bits counted in E4.

\subsection{Weights as Match Masks}
Let $B_{u,c}$ be the $m$-bit integer whose bit $k-1$ is 1 if child $k$ of $u$ is $c$. Bit-parallel algorithms call it the match mask of $c$~\cite{baezayates1992}.
\begin{proposition}[Weights are masks]\label{pr:mask}
$B_{u,c}$ is $2^mw_{u,c}$ with its $m$ bits reversed. The LCS length of a cue $q$ and a stored sequence of $U=\lceil L/m\rceil$ level-1 units follows from the weights with $O(|q|U)$ word operations.
\end{proposition}
\begin{IEEEproof}
The first claim restates \eqref{eq:unit}. For the second, let $V$ be $L$ ones, let $B$ concatenate the masks $B_{u,q_t}$ over the units, and set for each cue symbol $q_t$
\begin{equation}
V\leftarrow\big(V+(V\wedge B)\big)\vee\big(V\wedge\overline{B}\big). \label{eq:lcs}
\end{equation}
The number of zeros in $V$ at the end is the LCS length~\cite{crochemore2001,hyyro2005}. The carry passes from unit to unit at constant cost.
\end{IEEEproof}
A conventional system would keep the sequences and compute this table when a query arrives, or store it as a second structure. In HPVC the table is the memory. We use it in four read-outs.

\emph{Aligned:} the number of equal positions, $a=\sum_t[s_t=q_t]$, normalized as $2a/(|q|+L)$. \emph{Elastic:} $z=2\,\mathrm{LCS}(q,s)/(|q|+L)$. \emph{Adaptive:} substitutions favor the aligned score and shifts the elastic one, but the error type is unknown at test time. We compute both over the library and use the one whose winner stands out more, measured by $(z_{(1)}-z_{(2)})/\mathrm{sd}(z_{(2)},z_{(3)},\dots)$ for scores in descending order. \emph{Fragment vote:} each symbol $q_t$ of a fragment votes for offset $k-t$ for every set bit $k$ of its masks, and the largest sum over $2b+1$ neighboring offsets is the score.

\begin{theorem}[Retrieval under edits]\label{th:edit}
Let $d(a,b)=|a|+|b|-2\,\mathrm{LCS}(a,b)$, and let all stored sequences have length $L$ and pairwise distance at least $D$. If a cue differs from stored sequence $j$ by at most $e$ substitutions, insertions and deletions and $4e<D$, the elastic read-out returns $j$.
\end{theorem}
\begin{IEEEproof}
$d(a,b)$ is the number of insertions and deletions that turn $a$ into $b$ and is a metric. A substitution equals one deletion and one insertion, so $d(q,s_j)\le2e$. By the triangle inequality, $d(q,s_{j'})\ge D-2e>2e$ for $j'\ne j$. As $z=1-d(q,s)/(|q|+L)$ and the denominator is the same for all stored sequences, $s_j$ has the highest score.
\end{IEEEproof}

\subsection{Prediction and Continual Storage}
For a context $c_1,\dots,c_t$, HPVC intersects shifted masks,
\begin{equation}
R_0=B_{c_t},\qquad R_{j}=R_{j-1}\wedge(B_{c_{t-j}}\ll j), \label{eq:suffix}
\end{equation}
where $B_c$ covers all stored sequences and $\ll$ shifts towards later positions. The set bits of $R_j$ are the stored positions that share the last $j+1$ symbols with the context. The successors at the largest usable $j$ vote. This is a variable-order predictor without a table of contexts.

New sequences create new units and never change an existing weight, so stored content cannot be overwritten. A growing library can still make a cue ambiguous, and the experiments measure this effect.

\section{Experimental Design}\label{sec:setup}
Table~\ref{tab:overview} lists the experiments. The text is an excerpt of Shakespeare's plays (65 symbols), the DNA is the chloroplast genome of \emph{Arabidopsis thaliana}~\cite{sato1999}, the melodies are the soprano pitch changes of the Bach chorales~\cite{boulanger2012} without duplicates, and the handwriting is Omniglot~\cite{lake2015}. A cue is a stored sequence with independent substitutions, insertions and deletions, whose rates add up to the error rate $e$.

\begin{table*}[!t]
\caption{Experiments, Data and Main Outcomes}\label{tab:overview}\centering\footnotesize\setlength{\tabcolsep}{4pt}
\begin{tabular}{@{}lllp{7.5cm}l@{}}
\toprule
& Question & Data & Main outcome & Details \\
\midrule
E1 & Precision law & Random, 4 number formats & Theory and simulation differ by \V{e01mean} points on average over \V{e01n} settings & Fig.~\ref{fig:theory}(a), \SR{tab:e01} \\
E2 & Noise horizon & Random and worst case & Guaranteed prefix is attained exactly; base 2 is best on average & Fig.~\ref{fig:theory}(b), \SR{fig:e02mean} \\
E3 & Length and noise & Text, up to 262\,144 symbols & HPVC exact at all lengths; flat column fails beyond 53 & Fig.~\ref{fig:theory}(c), (d), \SR{tab:e03} \\
E4 & Storage & Text, DNA, melodies & \V{e04DNA}--\V{e04Text} bit/symbol, more than a fixed-length code & \SR{tab:e04}, \SR{fig:e04unit} \\
E5 & Effect of one error & Random & Original score depends on the error position, elastic score does not & \SR{fig:e05}, \SR{tab:e05} \\
E6 & Error channels & 500 random sequences & No fixed read-out suits all channels; the adaptive one does & Fig.~\ref{fig:retrieval}(a)--(c), \SR{tab:e06} \\
E7 & Real melodies & 372 chorale melodies & Elastic read-out on par with edit distance and DTW & Fig.~\ref{fig:retrieval}(d), \SR{tab:e07} \\
E8 & Noisy letters & 26 glyphs, $50\times50$ pixels & Original read-out fails from underflow; aligned read-out reads \V{e08al}\,\% at 40\,\% flips & \SR{tab:e08} \\
E9 & One-shot characters & Omniglot, 400 trials & 63.0\,\%, on par with edit distance, far below trained models & \SR{tab:e09} \\
E10 & Fragments & Genome, 301 segments & Exact without errors; fitting edit distance better with errors & \SR{tab:e10} \\
E11 & Continual storage & 80 melodies, 5 tasks & HPVC keeps 100\,\%, EWC at most \V{e11EWCmax}\,\% & Fig.~\ref{fig:learning}(a), Table~\ref{tab:e11} \\
E12 & Prediction & 222/74/76 chorales & 53.3\,\% against 57.0\,\% for the LSTM & Fig.~\ref{fig:learning}(b), \SR{tab:e12} \\
E13 & Run time & Up to 50\,000 sequences & \V{e13sp32}--\V{e13sp2048} times faster than dynamic programming & Fig.~\ref{fig:learning}(d), \SR{tab:e13} \\
E14 & Ablation & Melodies, random & Alignment and length normalization are both essential & \SR{tab:e14}, \SR{fig:e14b} \\
E15 & Better devices & 372 chorale melodies & Ten doublings of the resolution: flat column recalls none; HPVC recalls all with 4-bit weights & Fig.~\ref{fig:outlook}(a), \SR{tab:e15} \\
E16 & Retention and prediction & 222/74/76 chorales & Together only in a pair of two systems, which reaches \V{e16combG}\,\% on unseen notes & Fig.~\ref{fig:outlook}(b), \SR{tab:e16} \\
E17 & Growth of the stream & Up to $3\times10^7$ symbols & Search time is linear in the stream; prediction gains \V{e17gain} points per tenfold data & Fig.~\ref{fig:outlook}(c), (d), \SR{tab:e17} \\
\bottomrule
\end{tabular}
\end{table*}

The \emph{original} column uses the score of Section~\ref{sec:sim}. A cue symbol that no longer occurs is ignored, which is lenient towards the method. We compare with a modern Hopfield network~\cite{ramsauer2021}, hyperdimensional computing (HDC) with 8192 dimensions~\cite{kanerva2009}, 3-gram counts (E6 and E7; \SR{tab:e06}, \SR{tab:e07}), DTW, and edit distance on an explicit list of the sequences. The last keeps all data and is a strong reference.

The learned references are a two-layer LSTM, a two-layer causal Transformer and a two-layer selective state-space model (Mamba)~\cite{gu2023}, trained with Adam~\cite{kingma2015}. In E7 the LSTM and the Transformer classify melodies and see fresh cues from the test channel. They train until their accuracy on held-out cues has not improved for 1500 steps, or for 8000 steps. In E11 we add EWC and a replay buffer of four melodies per task to the LSTM and the Transformer. The EWC penalty was chosen from 12 values between $10^{-5}$ and $10^6$ on a separate task order. HTM is our compact implementation of~\cite{hawkins2016}. We searched 24 combinations of cells per column, activation threshold, punishment and initial permanence on 16 melodies of that task order. Supplement~\SR{sec:settings} documents all settings and both searches. The networks are small (68\,000 to 336\,000 parameters in E11) because the libraries are small and all runs used two CPU cores. Their size does not explain the forgetting: every network learns the last task of 640 notes completely, and the LSTM with full replay holds all five. HPVC has no trained parameter and uses $m=32$ for retrieval, which is exact in double precision.

Curves show means with 95\,\% $t$ intervals over five seeds in E6 and three seeds in E7 and E10--E12. E8 and E9 use Wilson intervals~\cite{wilson1927}. Run times are for one thread.

\begin{figure*}[!t]
\centering\includegraphics[width=\textwidth]{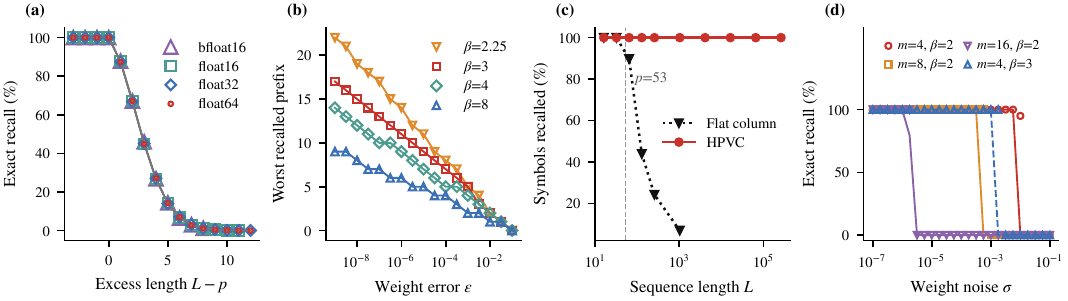}
\caption{Limits of a weight. (a) E1: exact recall of a flat column in four number formats ($M=8$); the line is \eqref{eq:prob}. (b) E2: shortest correct prefix over 4000 sequences (markers) and the guarantee of Theorem~\ref{th:horizon} (lines). (c) E3: recall of text without noise. (d) E3: exact recall of 16\,384 symbols under Gaussian weight noise (markers) and the bound \eqref{eq:bound} (lines), with $\beta^{-m}/2$ of Theorem~\ref{th:margin}(a) in place of $2^{-(m+1)}$ for $\beta=3$ (dashed).}
\label{fig:theory}
\end{figure*}

\section{Results}\label{sec:results}
\subsection{Capacity, Noise and Storage (E1--E4)}
The four number formats fall on the single curve predicted by \eqref{eq:prob} (Fig.~\ref{fig:theory}(a)). Over \V{e01n} combinations of format, alphabet and length, theory and simulation differ by \V{e01mean} percentage points on average and \V{e01max} at most, which is within sampling error. The guaranteed prefix of Theorem~\ref{th:horizon} is attained exactly by worst-case sequences at every base and error level (Fig.~\ref{fig:theory}(b)). On typical sequences base 2 nevertheless has the longest mean prefix.

On text, the flat column loses symbols once the length exceeds 53 and recalls 6.9\,\% of 1024 symbols, while HPVC recalls 262\,144 symbols without error (Fig.~\ref{fig:theory}(c)). Under Gaussian noise its recall collapses where \eqref{eq:bound} predicts and never falls below the bound (Fig.~\ref{fig:theory}(d)). A sixteenfold increase of the length did not change the tolerated noise on our grid, whose steps are a factor of 1.8, whereas halving $m$ from 8 to 4 raised it by more than an order of magnitude. When weights are rounded, exact recall sets in at $m$ bits and not earlier (Fig.~\ref{fig:learning}(c)).

Bounded precision has a price. \SR{tab:e04} counts all synapses with their digits and addresses. HPVC needs \V{e04Text} bits per symbol for text, \V{e04DNA} for DNA and \V{e04Melody} for melodies, more than fixed-length codes and general compressors. The extra bits pay for weights that tolerate noise and serve directly as match masks.

\begin{figure*}[!t]
\centering\includegraphics[width=\textwidth]{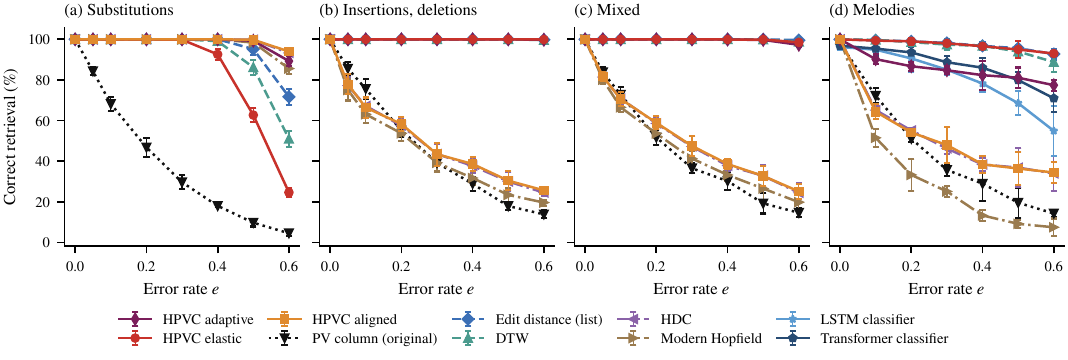}
\caption{Retrieval from corrupted cues. (a)--(c) E6: 500 random sequences ($L=48$, $M=8$) under three error channels. (d) E7: 372 chorale melodies, where half of the errors are substitutions. Means with 95\,\% intervals.}
\label{fig:retrieval}
\end{figure*}

\subsection{Retrieval (E5--E10)}
One changed symbol shows the defect of the original score (\SR{fig:e05}). A substitution at the first of 32 positions lowers it to 0.09, and one in the second half is invisible. The elastic score loses the same small amount everywhere. When one stored sequence shares only its first symbol with the cue and another shares all but the first, the original read-out prefers the wrong one in 92--100\,\% of the trials (\SR{tab:e05}).

\emph{Random sequences.} Position-based methods, namely the aligned read-out, HDC and the modern Hopfield network, resist substitutions but fail after insertions and deletions (Fig.~\ref{fig:retrieval}(a)--(c), Table~\ref{tab:retr}). The elastic read-out keeps at least 98\,\% at $e=0.6$ in the channels with shifts and only 25\,\% under pure substitutions. The adaptive read-out keeps 89\,\% under substitutions, where edit distance reaches 72\,\%, and at least 97\,\% in the other channels, without knowledge of the channel.

\begin{table}[!t]
\caption{Correct Retrieval (\%) in Five Tasks. E6: $e=0.6$; E7: $e=0.4$; E8: 40\,\% Flipped Pixels; E9: One-Shot Omniglot}\label{tab:retr}\centering\footnotesize\setlength{\tabcolsep}{3.4pt}\begin{tabular}{lccccc}
\toprule
Method & Subst. & Shifts & Melodies & Letters & Omniglot \\
\midrule
HPVC elastic & 24.6 & \textbf{99.9} & 96.6 & 3.7 & 63.0 \\
HPVC aligned & \textbf{94.0} & 25.6 & 38.4 & 86.3 & 40.8 \\
HPVC adaptive & 89.3 & 99.8 & 82.3 & 69.4 & 54.2 \\
PV column (original) & 4.5 & 13.8 & 28.9 & 5.4 & 17.2 \\
Edit distance (list) & 71.7 & 99.8 & \textbf{96.8} & -- & 63.2 \\
DTW & 51.0 & 99.6 & \textbf{96.8} & -- & \textbf{63.8} \\
HDC & 93.3 & 24.5 & 38.4 & -- & -- \\
Modern Hopfield & 85.6 & 19.6 & 13.3 & \textbf{98.8} & -- \\
LSTM classifier & -- & -- & 78.2 & -- & -- \\
Transformer classifier & -- & -- & 86.0 & -- & -- \\
\bottomrule
\end{tabular}

\end{table}

\emph{Melodies.} Real melodies share phrases and are harder to separate. The elastic read-out, edit distance and DTW lead with 96.6\,\%, 96.8\,\% and 96.8\,\% at $e=0.4$. The original read-out reaches 28.9\,\%.
The converged classifiers know the error channel and identify \V{e07L0}\,\% (LSTM) and \V{e07T0}\,\% (Transformer) of the clean melodies, but only \V{e07L4}\,\% and \V{e07T4}\,\% at $e=0.4$ (Fig.~\ref{fig:retrieval}(d)). They need \V{e07Lmin} and \V{e07Tmin} minutes of training for this library and new training for every added melody, while HPVC stores it in one pass.

\emph{Letters and handwriting.} The original demonstration used 26 letters whose $2\times2$ pixel blocks form 16 basic units. With independent pixel flips its read-out fails even without noise, because the place values of the first inked blocks lie below double precision. This is Theorem~\ref{th:span} at work. With equal weights the same digits identify \V{e08al}\,\% at 40\,\% flips, and a pixel-level nearest neighbor \V{e08nn}\,\%. The LCS of long sequences over few symbols is large by chance, so the elastic read-out is unsuitable here. On Omniglot, pen strokes coded by direction and location give 63.0\,\% for the elastic read-out. Edit distance (63.2\,\%), DTW on trajectories (63.8\,\%) and the modified Hausdorff distance~\cite{dubuisson1994} (61.2\,\%) lie within its interval of 58.2--67.6\,\%. Trained models have error rates of a few per cent~\cite{lake2015,lake2019}.

\emph{Fragments.} The fragment vote locates error-free fragments of 32 nucleotides among 301 genome segments in all cases. With 10\,\% errors and 64 nucleotides it reaches 93.7\,\%, below an 8-mer index (99.2\,\%) and fitting edit distance (100\,\%), because it ignores the order of matches within the band.

\subsection{Continual Storage and Prediction (E11, E12)}
Eighty melodies of 48 notes were stored as five tasks without access to earlier tasks. Each method then received eight notes and generated the other 40. Networks and HTM start from a reset state and thus know that the cue is a beginning. HPVC receives the same information as a start symbol.

\begin{figure*}[!t]
\centering\includegraphics[width=\textwidth]{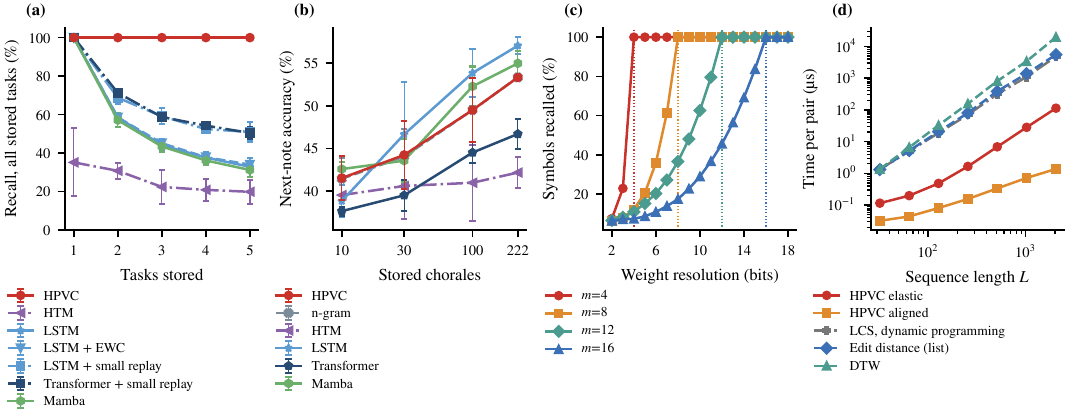}
\caption{(a) E11: mean recall over all tasks stored so far. (b) E12: next-note accuracy on 76 unseen chorales. (c) E3: recall of 4096 symbols against the weight resolution; dotted lines mark $m$ bits. (d) E13: single-thread time to compare a cue with one stored sequence. Means with 95\,\% intervals in (a) and (b).}
\label{fig:learning}
\end{figure*}

HPVC reproduces all melodies exactly at every stage (Fig.~\ref{fig:learning}(a), Table~\ref{tab:e11}). The plain networks learn each task perfectly and lose the earlier ones, so recall over all tasks ends at 31--33\,\%. EWC ends at \V{e11ewcl}\,\% for the LSTM and \V{e11ewct}\,\% for the Transformer. Small penalties leave the networks free to forget and large ones prevent learning (\SR{fig:ewc}). A replay buffer with a quarter of the melodies raises recall to \V{e11srl}\,\% and \V{e11srt}\,\%. Full replay restores the LSTM to 98.8\,\%, at the price of storing all data and retraining on it.

Without the start symbol HPVC recalls 79.5\,\% of the notes, since the same eight notes may occur inside another melody. This value hardly differs right after storage (79.7\,\% against 78.2\,\% on tasks 1--4), so the loss is ambiguity of the cue and not forgetting. Our HTM reaches \V{e11htm}\,\% after the parameter search. It predicts 91\,\% of the notes of 16 stored melodies from the true context, but in free recall its errors accumulate.

\begin{table}[!t]
\caption{E11: Recall (\%) after Five Tasks, Mean (Standard Deviation) over Three Seeds. Forgetting: Drop on Tasks 1--4 since Storage}\label{tab:e11}\centering\footnotesize\setlength{\tabcolsep}{3pt}\begin{tabular}{lccc}
\toprule
Method & Last task & All tasks & Forgetting \\
\midrule
HPVC & 100.0 (0.0) & 100.0 (0.0) & 0.0 (0.0) \\
HPVC, no start symbol & 84.8 (7.6) & 79.5 (0.9) & 1.6 (2.3) \\
8-gram & 42.8 (3.7) & 45.3 (0.8) & 6.5 (1.7) \\
HTM & 28.2 (8.4) & 19.9 (2.5) & 16.6 (4.2) \\
LSTM & 100.0 (0.0) & 32.9 (0.7) & 83.9 (0.8) \\
LSTM + EWC & 100.0 (0.0) & 34.0 (1.4) & 82.5 (1.8) \\
LSTM + small replay & 100.0 (0.0) & 51.0 (2.0) & 61.2 (2.5) \\
LSTM + full replay & 97.2 (4.9) & 98.8 (1.5) & -0.5 (2.0) \\
Transformer & 100.0 (0.0) & 32.5 (0.9) & 84.4 (1.1) \\
Transformer + EWC & 100.0 (0.0) & 33.9 (1.5) & 82.6 (1.9) \\
Transformer + small replay & 100.0 (0.0) & 50.4 (1.2) & 62.0 (1.5) \\
Mamba & 100.0 (0.0) & 31.2 (1.4) & 86.0 (1.8) \\
\bottomrule
\end{tabular}

\end{table}

On 76 unseen chorales HPVC predicts 53.3\,\% of the notes after storing 222 chorales, exactly as an $n$-gram model of validated order does, since \eqref{eq:suffix} finds the same contexts without a table (Fig.~\ref{fig:learning}(b)). The LSTM reaches 57.0\,\% and Mamba 55.0\,\%. HPVC recalls precedents and does not form abstractions.

\subsection{Run Time and Ablation (E13, E14)}
The elastic read-out is \V{e13sp32} times faster than the dynamic program for the same LCS at 32 symbols and \V{e13sp2048} times at 2048 (Fig.~\ref{fig:learning}(d)). A query against 50\,000 sequences of 64 symbols takes \V{e13q}\,ms, against 250\,ms for edit distance. An explicit list with precomputed masks could reach the same speed.

The ablation (\SR{tab:e14}) shows that equal digit weights alone help little (44.4\,\% against 41.5\,\% on melodies with $e=0.3$). Tolerance to offsets raises accuracy to 92.4\,\% and full alignment to 98.8\,\%. With one in ten digits misread, the elastic read-out still retrieves 85\,\% (Supplement~\SR{sec:ablation}).

\section{Distance to a Lifelong Memory (E15--E17)}\label{sec:outlook}
The last three experiments quantify the obstacles named in the Introduction. As the scale of a lifetime we take ten symbols per second for 16 hours a day over 80 years, or $T^*=1.7\times10^{10}$ symbols. All projections are conditional on the growth rates that we state. They do not cover what new ideas could achieve.

\begin{figure*}[!t]
\centering\includegraphics[width=\textwidth]{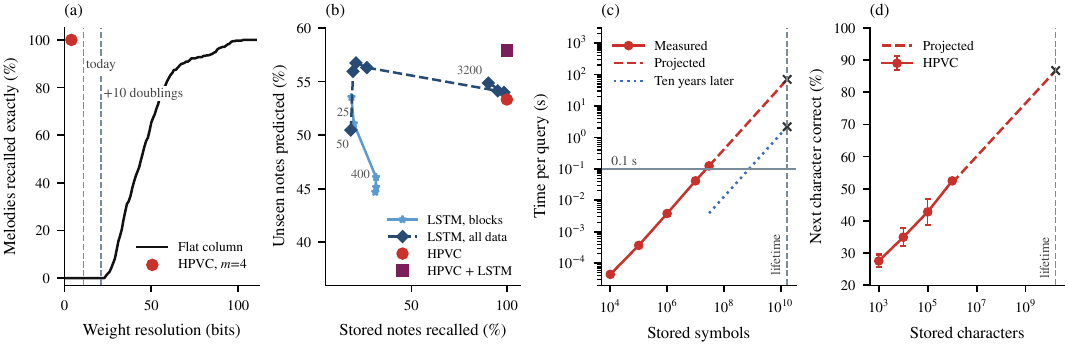}
\caption{Distance to a lifelong memory. (a) E15: melodies recalled exactly by a flat column against the weight resolution. Vertical lines: 2048 levels~\cite{rao2023} and ten further doublings. (b) E16: recall of stored chorales and prediction of unseen ones; gray numbers are training steps (per block or in total). (c) E17: time of one elastic query, single thread, with a linear projection to a lifetime (dashed) and the same after ten years of doubling speed every two years (dotted). (d) E17: next-character accuracy on unseen text, with a projection that is linear in the logarithm of the data. Means over three seeds in (b) and (d).}
\label{fig:outlook}
\end{figure*}

\emph{Better devices (E15).} We stored each of the 372 melodies in a flat column with uniform weight levels and no noise. With the 11 digits of today's best devices the column recalls no melody, and with 21 digits, ten doublings later, it still recalls none (Fig.~\ref{fig:outlook}(a)). Half of the melodies need \V{e15half} digits and all of them \V{e15all}. HPVC recalls all with four-bit weights. A better code would not rescue a fixed set of weights. By Theorem~\ref{th:need}, 22 weights that can hold any sequences of the same total length (\V{e15total} notes) need at least \V{e15fixed} digits each. At one doubling per year this takes more than \V{e15years} years. Only a change of architecture avoids this law.

\emph{Retention and prediction (E16).} The 222 training chorales arrived in five blocks. We measured the recall of stored chorales from eight notes, as in E11, and the prediction of 76 unseen chorales (Fig.~\ref{fig:outlook}(b)). HPVC recalls \V{e16hR}\,\% and predicts \V{e16hG}\,\%. An LSTM trained block by block predicts \V{e16sG}\,\% at best while it recalls \V{e16sR}\,\%, and longer training on each block lowers the prediction. With all data at hand for repeated training, the LSTM predicts \V{e16jG}\,\% after \V{e16jS} steps, when it recalls \V{e16jR}\,\%, and recalls \V{e16jRR}\,\% after 1600 steps, when it predicts \V{e16jGG}\,\%. Retention and prediction are thus not exclusive, but the LSTM reaches both only by keeping and replaying all data. The obvious remedy is a pair: HPVC recalls, and a mixture of HPVC and the block-trained LSTM predicts. The pair recalls \V{e16cR}\,\% and predicts \V{e16combG}\,\%. It is the best choice in this test, but it consists of two systems, one of them trained by gradients at full precision, and its gain over the best LSTM is about one point.

\emph{Growth of the stream (E17).} The time of an elastic query with 64 symbols grew with the power \V{e17slope} of the stored symbols up to $3\times10^7$ (Fig.~\ref{fig:outlook}(c)). At $T^*$ one query would take \V{e17life}\,s on one thread. If speed doubled every two years, ten years would shorten it to \V{e17ten}\,s, still \V{e17gap} times longer than a response time of 0.1\,s. Parallel hardware can divide this time, but not the work per query, which also grows with the cue. Memory size is a smaller problem: at the cost measured in E4, $T^*$ symbols of text occupy about \V{e17gb}\,GB. Prediction improves slowly. On Shakespeare's text the accuracy of HPVC rises from \V{e17a3}\,\% to \V{e17a6}\,\% between $10^3$ and $10^6$ stored characters, or \V{e17gain} points per tenfold increase (Fig.~\ref{fig:outlook}(d)). Even if this rate held without saturation, which is optimistic, a lifetime of text would give \V{e17alife}\,\%.

\SR{tab:gap} summarizes the position. We conclude that the first obstacle can be removed by architecture, while the other two need new principles: tolerant search that skips most of the past with a guarantee, and abstraction within weights of a few bits that never overwrites.

\section{Discussion}\label{sec:discussion}
\subsection{Is This More Than Chunking and Fast LCS?}
As software, HPVC could be described as a chunked list with shared nodes and precomputed bit masks. The analysis adds the reason. The original model was presented with the remark that a finite set of real numbers could hold a library. Theorems~\ref{th:span}--\ref{th:need} show that physical weights cannot, whatever the code, and they turn the precision of a device into the unit length $m$. The masks are not computed from the data by a separate procedure but are the synaptic weights that a local, one-shot learning rule leaves behind. On hardware with multilevel synapses this means that storage, recall, comparison and prediction share one array of weights, for which 4-bit cells are sufficient by proof. The proof does not cover the routing between units, which must be digital or protected and would add area and energy in a mixed-signal circuit. We have tested the claims with simulated noise and quantization, not on a physical device.

\subsection{When to Use It}
HPVC fits tasks in which symbolic sequences must be stored after one exposure, never lost, and found again from distorted cues, such as gesture commands, motif libraries or event logs on small devices. The elastic read-out suits insertions and losses, the aligned one pure substitutions, and the adaptive one unknown error types, at a cost of 14 points on melodies. With ample memory, an explicit list with edit distance is at least as accurate in several tasks.

\subsection{Limitations}
\emph{Search is linear in the library.} Retrieval joins the level-1 masks of every stored sequence and takes $O(|q|NL/m)$ word operations for $N$ sequences. A bound on the LCS from the units that a cue can match would allow whole subtrees to be skipped, which is the most useful extension. \emph{Symbols are given.} The quality of the symbols bounds the quality of the memory, as E8 and E9 show. \emph{Addresses must be intact.} A wrong address near the root misdirects a subtree. \emph{Chunk boundaries are fixed.} An insertion in the stored stream shifts later chunks and prevents sharing. \emph{Baselines are small.} The networks have fewer than 0.4 million parameters, and the low recall of HTM applies to our own implementation and to a small alphabet, not to HTM in general. A comparison with a reference HTM and with large Transformers that use retrieval or external memory is future work. \emph{Biology is a loose guide.} We do not claim that synapses store binary digits.

\section{Conclusion}\label{sec:conclusion}
A place-value weight of $p$ bits recalls a sequence exactly if and only if no symbol recurs over more than $p$ positions. Binary digits are the most noise-tolerant content of a bounded weight, and a fixed error bounds the digits per weight for any memory. HPVC accepts this bound, keeps a few digits in each weight and stores units of units. Because its weights are match masks, one array supports recall, elastic retrieval, fragment search and prediction. Our projections indicate that ten years of better devices and faster processors would still leave a lifelong memory out of reach. The agenda is hierarchical search that skips most of the past, and learned symbols in weights of a few bits.

\section*{Data and Code Availability}
All data sets are public. Code, seeds and result files for all experiments are in the supplement and in the repository below.

{\raggedright\noindent Code: \url{https://github.com/YiZengHsieh/hpvc-sequence-memory}\\
Demo: \url{https://yizenghsieh.github.io/neural-column-memory/en.html}\\
Video: \url{https://www.youtube.com/watch?v=nE3DRqe8YL4}\par}

\section*{Acknowledgment}
In accordance with the IEEE policy on AI-generated content, the authors disclose the use of an AI system~\cite{claude2026}. It contributed to the derivation and proofs of the results in Sections~\ref{sec:flat} and~\ref{sec:hpvc}, to the code and execution of the experiments in Sections~\ref{sec:setup}--\ref{sec:outlook}, and to drafting the text of all sections. The authors set the research topic and the scope of the study, independently verified the proofs, the code and the experimental data, and take full responsibility for the content.

\bibliographystyle{IEEEtran}
\bibliography{refs}
\end{document}